\documentclass{article}

\usepackage[preprint]{neurips_2026}

\usepackage[utf8]{inputenc} 
\usepackage[T1]{fontenc}    
\usepackage{hyperref}       
\usepackage{url}            
\usepackage{booktabs}       
\usepackage{amsfonts}       
\usepackage{nicefrac}       
\usepackage{microtype}      
\usepackage{xcolor}         

\usepackage{mathtools, amssymb, amsmath, mathrsfs, amsthm}
\usepackage{multicol, multirow}

\newtheorem{theorem}{Theorem}[section]
\newtheorem{proposition}[theorem]{Proposition}
\newtheorem{lemma}[theorem]{Lemma}
\newtheorem{corollary}[theorem]{Corollary}
\newtheorem{assumption}[theorem]{Assumption}

\newtheorem{definition}[theorem]{Definition}
\newtheorem{remark}[theorem]{Remark}

\newtheorem*{informaltheorem}{Theorem(Informal)}

\title{Transformers Subsume MLPs: Direct Transfer of Approximation Rates}

\author{
Youngjoon Hong\\
Department of Mathematical Sciences, Seoul National University\\
Seoul, Republic of Korea\\
\texttt{hongyj@snu.ac.kr}
\And 
Seungchan Ko\\
Graduate School of AI for Math, Korea Advanced Institute of Science and Technology\\
Daejeon, Republic of Korea\\
\texttt{seungchan.ko@kaist.ac.kr}
\And 
Changhoon Song\\
Research Institute of Mathematics, Seoul National University\\
Seoul, Republic of Korea\\
\texttt{changhoon.song93@snu.ac.kr}
}

\newcommand{\cB}{\mathcal{B}}

\newcommand{\cF}{\mathcal{F}}

\newcommand{\cH}{\mathcal{H}}

\newcommand{\cL}{\mathcal{L}}

\newcommand{\cN}{\mathcal{N}}

\newcommand{\cT}{\mathcal{T}}

\newcommand{\cW}{\mathcal{W}}

\newcommand{\bN}{\mathbb{N}}

\newcommand{\bR}{\mathbb{R}}

\newcommand{\bZ}{\mathbb{Z}}

\newcommand{\eps}{\varepsilon}

\newcommand{\norm}[1]{\left\vert#1\right\vert}
\newcommand{\Norm}[1]{\left\Vert#1\right\Vert}

\newcommand{\FF}{\textrm{FF}}
\newcommand{\attn}{\textrm{Attn}}
\newcommand{\relu}{\textrm{ReLU}}

\begin{document}

\maketitle

\begin{abstract}
    Although recent theoretical studies have investigated the approximation properties of Transformer architectures, these results are often derived in isolation, and their relationship to classical multi-layer perceptrons (MLPs) remains unclear. In this paper, we show that Transformers subsume MLPs in terms of representation power by constructing an explicit implementation of MLPs with the equivalent number of parameters up to constant. Based on this equivalence, we prove that any approximation error rate achievable by MLPs can be transferred to Transformers without degradation, implying that approximation rates for Transformers follow automatically from those of MLPs. This perspective allows us to reinterpret existing approximation results for Transformers as direct corollaries of classical MLP theory. Furthermore, by leveraging recent advances in MLP approximation theory, we derive new approximation guarantees for Transformers that were previously unknown. Our results provide a unified and systematic framework for understanding Transformer approximation through the lens of classical neural network theory, showing that their approximation power is inherited from, and never weaker than, that of MLPs.
\end{abstract}

\section{Introduction}
Neural networks have achieved remarkable success across a wide range of applications, including computer vision, natural language processing, and scientific machine learning. Alongside these empirical advances, understanding the theoretical foundations of neural networks has become an important research direction. In particular, multi-layer perceptrons (MLPs) have been extensively studied from the viewpoint of approximation theory, leading to fundamental results such as universal approximation theorems, approximation rates over Sobolev or Barron spaces, and dimension-independent guarantees. These theories provide a mathematical explanation for the expressive power of neural networks and serve as a mathematical basis for deep learning frameworks.

Recently, transformer architectures have emerged as a central model in machine learning, particularly for sequence modeling and high-dimensional data processing. Despite their empirical success, however, the theoretical understanding of transformers remains comparatively limited. Since the attention and token-wise feedforward layers inherently differ from fully-connected layers, which constitutes multi-layer perceptrons (MLPs), existing approximation results for transformers are often developed independently from the MLP theory. 
This isolation makes the approximation capabilities of transformers still elusive across diverse function spaces, and leaves unresolved whether transformers are theoretically more or less expressive than MLPs.
In particular, while approximation theories on Barron space have been investigated extensively, it has remained unclear whether transformers achieve dimension-independent error rates in the Barron space framework.

In this paper, we construct a transformer that reproduces a given MLP and thereby prove that any approximation analysis on MLPs can be transferred to transformers. Specifically, we demonstrate that for given input and output token dimensions $d_x$ and $d_y$, and sequence length $n$, transformers can emulate MLPs from $\bR^{d_x\times n}$ to $\bR^{d_y\times n}$ using the equivalent number of parameters up to a constant depending on $d_x$ and $d_y$. Therefore, for given function $f:\bR^{d_x\times n}\rightarrow\bR^{d_y\times n}$, if MLPs achieve $\eps$ error with $O\left(h\left(\eps\right)\right)$ parameters then transformer achieves the same error with $O\left(h\left(\eps\right)\right)$ parameters. This implies that any approximation results on MLPs are directly applicable to transformers as corollaries, including Sobolev approximation results and dimension-independent error rates on the Barron spaces. Our main result can be informally summarized as follows:

\begin{informaltheorem}
    Any approximation theorem for MLPs immediately yields a corresponding approximation theorem for transformers with the equivalent error rates.
\end{informaltheorem}

Moreover, this theoretical extension encourages future work to focus more directly on fundamental questions: what transformers can do beyond the capabilities known for MLPs, whether they can be proven to be strictly more powerful than MLPs, and what theoretical advantages attention mechanisms possess over fully connected layers. 

The rest of the paper is organized as follows. Section~\ref{sec:related_works} briefly reviews the part of studies on universal approximation theorems for both MLPs and transformers. Section~\ref{sec:main_results} includes our main theorems and lemmas used to prove the theorem. The notations and definitions used in this paper can be found at the beginning of the section. We then introduce interesting corollaries, which disclose novel approximation theory on transformers in Section~\ref{sec:corollaries}. Lastly, we discuss promising research directions with current limitations and conclude in Section \ref{sec:conclusion}.

\section{Related Works}\label{sec:related_works}
Approximation theory of neural networks has been predominantly developed in the context of MLPs. A fundamental result is the universal approximation theorem (UAT), which states that shallow neural networks can approximate any continuous function on compact domains~\cite{cybenko1989approximation,hornik1991approximation,LESHNO1993861}. While these results establish expressive completeness, they do not provide quantitative estimates on approximation efficiency.

Subsequent studies have focused on deriving explicit error rates for MLPs under various regularity assumptions. In particular, for functions in H\"older or Sobolev spaces, approximation rates typically depend on the input dimension and its smoothness, reflecting the curse of dimensionality. For instance, an error rate of $\relu$ networks on Sobolev spaces and H\"older spaces has been established. Precisely, a $\relu$ network requires $O\left(\eps^{-d/n}\right)$ parameters to approximate a target function in Sobolev space $f\in W^{n,\infty}\left(\bR^d\right)$ within $\eps$ error \cite{yarotsky2017error}. For a target function in H\"older space $f\in\cH^{\beta}\left(\bR^d\right)$, a $\relu$ network needs width of $O\left(\eps^{-d/\beta}\right)$ and depth of $O\left(\log\eps^{-1}\right)$ to achieve $\eps$ error \cite{SCHMIDTHIEBER2021119}.

In parallel, another line of researches has investigated a regularity conditions that is sufficient to overcome the curse of dimensionality. Since Barron-type condition was proposed in \cite{barron1994approximation}, recent studies have shown functional properties on Barron spaces and achieved various dimension-independent approximation rates \cite{siegel2020approximation,liao2025spectral, song2026sobolev}.

Although these results provide a comprehensive understanding of approximation properties of MLPs, they are inherently limited to feedforward structure. Consequently, there have been efforts to find approximation error rate for modern architectures such as transformer.

Transformers incorporate token-wise feedforward and attention mechanisms to model sequence to sequence functions. Transformers have achieved remarkable empirical success and have been widely adopted in practice, and the UAT for transformer with respect to $L^p$ and $L^\infty$ norms have been proved in \cite{Yun2020Are} and \cite{Silas2023Sumformer}, respectively. Assuming H\"older regularity on a target function, similar error rates have been found in \cite{Liao2024ScalingLaws,jiao2025approximation}: $f\in\cH^{\beta}\left(\bR^{d\times n}\right)$ can be approximated within $\eps$ error with width of $O\left(\eps^{-dn/\beta}\right)$ and depth of $O\left(\log\eps^{-1}\right)$. A following study adopted additional activation such as floor or exponential and proved those help transformer to overcome the curse of dimensionality under H\"older regularity condition \cite{Jiao2026TransformersCan}. Despite the similarity in the obtained error rates, prior theoretical results for transformers have been derived independently from those for MLPs.

In this work, we bridge this gap by showing that transformers can directly implement an MLP with only a constant-factor overhead; namely, transformers require only a constant-factor increase in the number of parameters to achieve the same error. This immediately implies that approximation guarantees for transformers follow from the corresponding results for MLPs. From this viewpoint, existing approximation rates for transformers can be understood as corollaries of classical MLP theory, and, more importantly, it allows us to extend these guarantees to broader function classes that have not been previously analyzed in the transformer literature, such as Sobolev and Barron spaces.

\section{Main Results}\label{sec:main_results}
In this section, we construct a transformer that implements an MLP and compare its number of parameters. We first demonstrate that transformer layers can compute a linear layer. Then, we extend to MLPs, the composition of activation and linear layers. Although the extension assumes that the activation is equivalent to identity under relation to be clarified, the assumption is sufficiently general to cover most activation functions used in practice, including $\relu$, GeLU, Sine, or others. As a result, our results are applicable to conventional and even more general transformer architectures.

\subsection{Notations}
Let $d_x,d_y\in\bN$ be the input and output token dimension, and $n$ be the length of the sequence. We use matrix notation to refer to a length $n$ sequence of $d$-dimensional tokens: for $X\in\bR^{d_x\times n}$, the $i$-th entry of the $j$-th token is denoted by $X[i,j]$. Each column or row of the matrix $X$ is represented by $X[:,j]$ or $X[i,:]$. In the proof of the main theorem, we often write a matrix by clarifying its entries as $X=\left(x_{i,j}\right)_{i,j}$. For instance, for given $i$ and $k$, matrix $\left( w_{i,j,k,l} \right)_{j,l}$ is the matrix whose $\left(j,l\right)$ entry is $w_{i,j,k,l}$. We write $O$ for the zero vector or matrix with subscript indicating its dimension: $O_{d_x}$ is zero vector in $\bR^{d_x}$ and $O_{d_x,n}$ is zero matrix in $\bR^{d_x\times n}$. Similarly, we write $\mathbf{1}$ for one vector or matrix with subscript. The identity matrix in $\bR^{n\times n}$ is represented by $I_n$.

We define a transformer block as a composition of token-wise feedforward layers and self-attention layers. A token-wise feedforward layer, $\FF$ from $\bR^{d_x\times n}$ to $\bR^{d_y\times n}$, is given by
\begin{equation}
    \FF\left(X\right) = W_2\relu\left(W_1X+b_1\right)+b_2,
\end{equation}
where $W_1\in\bR^{m\times d_x}$ and $\bR^{d_y\times m}$ are weight matrices, and $b_1\in\bR^m$ and $\bR^{d_y}$ are bias vectors for some $m\in\bN$. We call composition of feedforward layers MLP. The attention layer, $\attn$ from $\bR^{d_x\times n}$ to $\bR^{d_y\times n}$, is given by
\begin{equation}
    \attn\left(X\right) = X + \sum_{i=1}^h \left(V_iX\right)\sigma\left[\left(K_iX\right)^T\left(Q_iX\right)\right],
\end{equation}
where $h$ is a number of heads, $\sigma$ is a column-wise softmax activation, and $V_i\in \bR^{d_y\times d_x}$, $K_i\in\bR^{m\times d_x}$, and $Q_i\in\bR^{m\times d_x}$ are value, key, and query matrices for some $m\in\bN$, respectively. In addition, we use learnable additive positional encoding $PE\in\bR^{d_x\times n}$.

In the following subsection, we demonstrate that an MLP with activation function $\rho$ can be reproduced by a transformer, whose feedforward layer leverages $\relu$ and $\rho$ activation function. Specifically, we assume that the activation satisfies the following assumption.
\begin{assumption}\label{assump:activation}
    For an activation function $\rho:\bR\rightarrow\bR$, we assume that there exist sequence of $W_1,W_2,b_1,b_2\in\bR$ such that
    \begin{equation}
        W_2\rho\left(W_1x+b_1\right)+b_2 \xrightarrow{\mathrm{unif}} x,\quad x\in\Omega
    \end{equation}
    for a compact domain $\Omega\subset\bR$.
\end{assumption}

Notably, any activation function $\rho$ that is locally $C^1$ near a point with non-vanishing derivative, satisfies the assumption. For instance, for $\rho=\relu$, we can choose sufficiently large $C>0$ so that $\rho\left(x+C\right)-C=x$ for all $x\in\Omega$.

\begin{proposition}
    If there exists $a\in\bR$ and $\delta>0$ such that $\rho'\left(a\right)\ne0$ and $\rho \in C^1\left(a-\delta,a+\delta\right)$, then $\rho$ satisfies \textrm{Assumption}~\ref{assump:activation}.
\end{proposition}
\begin{proof}
    Without the loss of generality, we may assume $\Omega\subset\left[0,1\right]$ and $\delta<1$. For any positive $\eps<1$, let us consider
    \begin{equation}
        f_{\eps}\left(x\right) \coloneqq \frac{1}{\eps\rho'\left(a\right)}\left(\rho\left(a+\eps x\right) -\rho\left(a\right)\right).
    \end{equation}
    Since $f_{\eps}\left(x\right) = x + \frac{1}{\eps}o\left(\eps\right)$, we have $f_{\eps}\xrightarrow{unif} x$ on $\Omega$.
\end{proof}

We use this property to implement an MLP that applies $\rho$ only to a part of the components. In the proof of Lemma~\ref{lemma:feedforward_network}, we construct some layer from $\bR^{d_x+2d_y}$ to $\bR^{d_x+2d_y}$ which apply $\rho$ only on $\left(d_x+1\right)$-th to $\left(d_x+d_y\right)$-th rows. Since the identity function can be uniformly approximated within arbitrary error with a fixed architecture illustrated in Assumption~\ref{assump:activation}, we can replace such layers, which apply $\rho$ to a part of components, with a composition of two normal layers, which apply $\rho$ to all components. We formally state this using an equivalence relation.

\begin{definition}
    Let $f\left(x;\theta\right)$ be a parameterized function and $g\left(x\right)$ be a target function. If for any compact domain $\Omega$, there exists a sequence of parameters $\theta$ such that
    \begin{equation}
        f\left(x;\theta\right) \xrightarrow{unif} g\left(x\right), \quad x\in\Omega,
    \end{equation}
    we say that $f$ is equivalent to $g$ and denote by $f\sim g$.
\end{definition}

We can rewrite Assumption~\ref{assump:activation} that $\FF$ with $\rho$ activation is equivalent to the identity function. The following proposition shows composition of equivalent functions is equivalent, provided continuity.

\begin{proposition}
    Suppose two parameterized functions $f_1\left(x;\theta_1\right)$ and $f_2\left(x;\theta_2\right)$ are equivalent to $g_1$ and $g_2$, respectively. If $g_1$ and $g_2$ are continuous, then we have $f_2\left(\cdot;\theta_2\right)\circ f_1\left(\cdot;\theta_1\right)$ is equivalent to $g_2\circ g_1$.
\end{proposition}
\begin{proof}
    For any $\Omega$ and $0<\eps<1$, there exists $\delta>0$ such that
    \begin{equation}
        \norm{x-y} < \delta \Longrightarrow \norm{g_2\left(x\right)-g_2\left(y\right)} < \frac{1}{2}\eps, \quad \forall x,y\in\Omega.
    \end{equation}
    If $\theta_1,\theta_2$ satisfy
    \begin{equation}
        \Norm{g_1-f_1}_{L^{\infty}\left(\Omega\right)} < \delta, \quad \Norm{g_2-f_2}_{L^{\infty}\left(g_2\left(\Omega'\right)\right)} < \frac{1}{2}\eps,
    \end{equation}
    where $\Omega'$ is a compact set including union of $1$-ball whose center lies on $\Omega$, then we have
    \begin{align}
        &\norm{g_2\left(g_1\left(x\right)\right) - f_2\left(f_1\left(x;\theta_1\right);\theta_2\right)} \\
        &\le \norm{g_2\left(g_1\left(x\right)\right)-g_2\left(f_1\left(x;\theta_1\right)\right)} + \norm{g_2\left(f_1\left(x;\theta_1\right)\right)-f_2\left(f_1\left(x;\theta_1\right);\theta_2\right)}\\
        &\le \frac{1}{2}\eps + \frac{1}{2}\eps\\
        &\le \eps,
    \end{align}
    for all $x\in\Omega$.
\end{proof}
In particular, if two networks consist of equivalent layers to each other, then the networks are also equivalent. As one network can approximate the other one within an arbitrarily small error without changing structure, two equivalent networks have exactly the same approximation rates in terms of the number of parameters. This allows us to use a simple illustration of our construction.

\subsection{Main Theorem}

\begin{lemma}\label{lemma:linear_layer}
    Let $L:\bR^{d_x\times n}\rightarrow\bR^{d_y\times n}$ be a linear function given by
    \begin{equation}
        L\left(X\right)[k,l] = \sum_{i=1}^{d_x}\sum_{j=1}^n w_{i,j,k,l}X[i,j], \quad w_{i,j,k,l}\in\bR.
    \end{equation}
    For any $\Omega\in\bR^{d_x\times n}$, there exists a transformer $\cT:\bR^{d_x\times n}\rightarrow\bR^{d_y\times n}$ with $10d_xd_y\left(2d_x+d_y+n\right)^2$ parameters such that
    \begin{equation}
        \cT\left(X\right) = L\left(X\right), \forall X\in\Omega.
    \end{equation}
\end{lemma}
\begin{proof}
    We illustrate a brief sketch of the construction step by step, remaining tedious details to the appendix. The proof consists of 7 steps. First, we use an additive positional encoding to split each column into a disjoint compact set. Then we expand the token dimension to store the computed result into the additional dimensions. The attention layer computes a linear sum across columns and splits columns into disjoint sets. Since softmax activation in the attention layer computes a normalized linear sum, following token-wise MLPs multiply distinct constants to distinct columns to recover the raw sum. We repeat attention and following MLPs for all $i$ and $k$. Lastly, we translate and project every output token onto $ d_y$-dimensional space.
    
    \paragraph{Step 1: Use positional encoding to distinguish each column.}
    Without loss of generality, we may assume $\Omega\subset \left[0,1\right]^{d_x\times n}$. Use learnable positional encoding $PE\in\bR^{d_x\times n}$ to translate each element lies in disjoint compact set: $X\mapsto X+PE$ such that
    \begin{equation}
        \left(X+PE\right)\left[:,j\right] = X[:,j] + 2j\cdot \mathbf{1}_{d_x}
    \end{equation}
    The positional encoding uses $d_xn$ parameters.

    \paragraph{Step 2: Use token-wise MLP to expand input dimension and encode position in one-hot vector.}
    Use token-wise MLP $\cF:\bR^{d_x}\rightarrow \bR^{d_x+n}$ to compute a map $\bR^{d_x\times n}\rightarrow \bR^{\left(2d_x+d_y+n\right)\times n}$:
    \begin{equation}
        \begin{pmatrix}
            X+PE
        \end{pmatrix} \mapsto
        \cF\left(X+PE\right) = \begin{pmatrix}
            X\\
            I_n\\
            O_{d_x,n}\\
            O_{d_y,n}
        \end{pmatrix}.
    \end{equation}
    Since this requires width of $4d_xn$ and depth of $2$, we need less than $4d_x\left(2d_x+d_y+n\right)n$ parameters.

    \paragraph{Step 3: Use one attention head to sum up across columns.}
    Choose large $C>0$ so that $\widetilde{w}_{i,j,k,l}\coloneqq w_{i,j,k,l}+C>0$ for all $i,j,k,l$. For $i\le d_x$ and $k\le d_y$, set the Key and Query matrices $K_{i,k},Q_{i,k}\in\bR^{n\times\left(2d_x+d_y+n\right)}$ and the Value matrix $V_{i,k}\in\bR^{\left(2d_x+d_y+n\right)\times \left(2d_x+d_y+n\right)}$ such that
    \begin{equation}
        V_{i,k}\begin{pmatrix}
            X \\ I_n \\ O_{d_x,n} \\ Y
        \end{pmatrix}
        \sigma\left[\left(K_{i,k}\begin{pmatrix}
            X \\ I_n \\ O_{d_x,n} \\ Y
        \end{pmatrix}\right)^T 
        \left(Q_{i,k}\begin{pmatrix}
            X \\ I_n \\  O_{d_x,n} \\ Y
        \end{pmatrix}\right)\right]
        = \begin{pmatrix}
            O_{d_x,n}\\
            O_{n,n}\\
            \left(\frac{1}{\sum_{j'=1}^n \widetilde{w}_{i,j',k,l}}\sum_{j=1}^n \widetilde{w}_{i,j,k,l}\cdot x[r,j]\right)_{r,l}\\
            O_{d_y,n}
        \end{pmatrix},
    \end{equation}
    for any $Y\in\bR^{d_y\times n}$. All of $K_{i,k}$, $Q_{i,k}$ and $V_{i,k}$ use no more than $\left(2d_x+d_y+n\right)^2$ parameters.

    \paragraph{Step 4: Use one attention head to split columns into disjoint sets.}
    For $B=\begin{pmatrix} 0\cdot\mathbf{1}_{d_x}& 2\cdot\mathbf{1}_{d_x}& \cdots& 2\left(n-1\right)\cdot\mathbf{1}_{d_x} \end{pmatrix}\in\bR^{d_x\times n}$, define the Value matrix $V\in\bR^{\left(2d_x+d_y+n\right)\times\left(2d_x+d_y+n\right)}$ to satisfy
    \begin{equation}
        V\begin{pmatrix}
            X \\ I_n \\ O_{d_x,n} \\ Y
        \end{pmatrix}
        \sigma\left[\left(K\begin{pmatrix}
            X \\ I_n \\ O_{d_x,n} \\ Y
        \end{pmatrix}\right)^T 
        \left(Q\begin{pmatrix}
            X \\ I_n \\ O_{d_x,n} \\ Y
        \end{pmatrix}\right)\right]
        = \begin{pmatrix}
            O_{d_x,n} \\ O_{n,n} \\ B \\ O_{d_y,n} 
        \end{pmatrix}.
    \end{equation}

    Hence, after the self-attention with two heads, 
    \begin{align}
        \attn_{i,k}\left(Z\right) = Z + V_{i,k}Z\cdot\sigma\left[\left(K_{i,k}Z\right)^TQ_{i,k}Z\right] + VZ\cdot\sigma\left[\left(KZ\right)^TQZ\right]
    \end{align}
    maps
    \begin{equation}
        \begin{pmatrix} 
            X \\ I_n \\ O_{d_x,n} \\ Y 
        \end{pmatrix} 
        \mapsto \begin{pmatrix}
            X \\ I_n \\ \left(\frac{1}{\sum_{j'=1}^n \widetilde{w}_{i,j',k,l}}\sum_{j=1}^n \widetilde{w}_{i,j,k,l}\cdot x[r,j] + 2\left(l-1\right)\cdot\mathbf{1}_{d_x}\right)_{r,l} \\ Y
        \end{pmatrix}.
    \end{equation}
    These two attentions use $3\left(2d_x+d_y+n\right)^2 + \left(2d_x+d_y+2n\right)\left(2d_x+d_y+n\right)$ parameters.
    
    \paragraph{Step 5: Use token-wise MLP to multiply distinct constant to each column.}
    Note that in the third block of the above output, we have
    \begin{equation}
        \frac{1}{\sum_{j'=1}^n \widetilde{w}_{i,j',k,l}}\sum_{j=1}^n \left(\widetilde{w}_{i,j,k,l}\cdot x[r,j] + 2\left(j-1\right)\right) \in \left[2\left(l-1\right), 2\left(l-1\right)+1\right].
    \end{equation}
    Similarly to the step 2, we construct the MLP $\cF_{i,k}:\bR^{2d_x+d_y+n}\rightarrow\bR^{2d_x+d_y+n}$ such that
    \begin{equation}
        \cF_{i,k}\left(\frac{1}{\sum_{j'=1}^n \widetilde{w}_{i,j',k,l}}\sum_{j=1}^n \widetilde{w}_{i,j,k,l}\cdot x[r,j] + 2\left(l-1\right)\right)[d_x+n+r,l] = \sum_{j=1}^n \widetilde{w}_{i,j,k,l}\cdot x[r,j].
    \end{equation}
    Then use a token-wise MLP that adds $\sum_{j=1}^n\widetilde{w}_{i,j,k,l}X[i,j]$ to the last $d_y$ dimension:
    \begin{equation}
        \begin{pmatrix}
            X \\ I_n \\ \left(\sum_{j=1}^n\tilde{w}_{i,j,k,l}\cdot x[r,j]\right)_{r,l} \\ Y
        \end{pmatrix}
        \mapsto\begin{pmatrix}
            X \\ I_n \\ O_{d_x,n} \\ Y + \left( \mathbf{1}_{s=k}\cdot \sum_{j=1}^n\tilde{w}_{i,j,k,l}\cdot X[i,j]\right)_{s,l}
        \end{pmatrix}.
    \end{equation}
    The first MLP uses less than $4\left(2d_x+d_y+n\right)^2$ parameters, and the following linear map uses $\left(2d_x+d_y+n\right)^2$ parameters. Therefore, this step uses at most $5\left(2d_x+d_y+n\right)^2$ parameters.

    As a result, we have a transformer block $\cT_{i,k}$ consisting of two-head attention layer and token-wise MLP that computes
    \begin{equation}
        \cT_{i,k}\left(\begin{pmatrix}
            X \\ I_n \\ O_{d_x,n} \\ Y
        \end{pmatrix}\right)
        =\begin{pmatrix}
            X \\ I_n \\ O_{d_x,n} \\ Y + \left( \mathbf{1}_{s=k}\cdot \sum_{j=1}^n\tilde{w}_{i,j,k,l}\cdot X[i,j]\right)_{s,l}
        \end{pmatrix},
    \end{equation}
    and have less than $10\left(2d_x+d_y+n\right)^2$ parameters.

    \paragraph{Step 6: Repeat for all $i$ and $k$.}
    By stacking the transformer blocks for each $i$ and $k$, and  composite this transformer after the token-wise MLP encoder, we have the transformer
    \begin{equation}
        \cT_{d_x,d_y}\circ\cdots\circ\cT_{d_x,1}\circ\cT_{d_x-1,d_y}\circ\cdots\cT_{1,1}\circ \cF\left(X+PE\right),
    \end{equation}
    with less than $10d_xd_y\left(2d_x+d_y+n\right)^2$ parameters such that
    \begin{align}
        \left(\cT_{d_x,d_y}\circ\cdots\circ\cF\left(X+PE\right)\right)[2d_x+n+k,l] &= \sum_{i=1}^{d_x}\sum_{j=1}^n \tilde{w}_{i,j,k,l}\cdot X[i,j].
    \end{align}

    \paragraph{Step 7: Use one attention and linear layer to revert $\widetilde{w}_{i,j,k,l}$ back to $w_{i,j,k,l}$.}
    Set $K_{\textrm{avg}}=Q_{\textrm{avg}}=O_{n,n}\in\bR^{n\times n}$ and $V_{\textrm{avg}}\in\bR^{\left(2d_x+d_y+n\right)\times \left(2d_x+d_y+n\right)}$ to compute
    \begin{equation}
        V_{\textrm{avg}}\begin{pmatrix}
            X \\ I_n \\ O_{d_x,n} \\ Y
        \end{pmatrix}
        \sigma\left[\left(K_{\textrm{avg}}\begin{pmatrix}
            X \\ I_n \\ O_{d_x,n} \\ Y
        \end{pmatrix}\right)^T 
        \left(Q_{\textrm{avg}}\begin{pmatrix}
            X \\ I_n \\ O_{d_x,n} \\ Y
        \end{pmatrix}\right)\right]
        = \begin{pmatrix}
            O_{d_x,n} \\ O_{n,n} \\ O_{d_x,n} \\ -C\cdot \left(\sum_{i=1}^{d_x}\sum_{j=1}^n X[i,j]\right)\cdot\mathbf{1}_{d_y,n}
        \end{pmatrix}.
    \end{equation}
    Hence, the final attention layer becomes
    \begin{equation}
        \attn_{\textrm{avg}}\left(Z\right) = Z + V_{\textrm{avg}}Z\cdot\sigma\left[\left(K_{\textrm{avg}}Z\right)^TQ_{\textrm{avg}}Z\right],
    \end{equation}
    and following linear layer $\cL$ to project each token onto the last $d_y$ dimension complete the construction of the transformer:
    \begin{equation}
        \cT \coloneqq \cL\circ\attn_{\textrm{avg}}\circ\cT_{d_x,d_y}\circ\cdots\circ\cT_{1,1}\circ\cF\left(X+PE\right).
    \end{equation}
    This concludes the proof as the transformer has less than $C\left(d_x,d_y\right)n^2$ parameters.
\end{proof}

\begin{remark}
    Note that the softmax activation function $\sigma$ can be replaced by other activation function that preserves one-to-one correspondence on column vectors. In particular, the lemma holds for transformer whose activation function in attention layer is $\relu$.
\end{remark}

We use this result to reproduce MLP via a transformer network.

\begin{lemma}\label{lemma:feedforward_network}
    Let $m\in\bN$ and $\cF_{\textrm{wide}}:\bR^{d_x\times n}\rightarrow\bR^{d_y\times n}$ be a 2-layer MLP with $m$ nodes given by
    \begin{equation}
        \cF_{\textrm{wide}}\left(X\right)[k,l] = \sum_{r=1}^m v_{r,k,l}\cdot \rho\left(\sum_{i=1}^{d_x}\sum_{j=1}^n w_{i,j,r}X[i,j] + b_{r}\right).
    \end{equation}
    Then, for any compact $\Omega\subset\bR^{d_x\times n}$, there exists a MLP $\cF_{\textrm{deep}}$ with $\relu$ and $\rho$ activations such that
    \begin{equation}
        \cF_{\textrm{wide}}\left(X\right) \sim \cF_{\textrm{deep}}\left(X\right), \forall X\in\Omega,
    \end{equation}
    and has $Cnm$ parameters, where $C=C\left(d_x,d_y\right)$ is a constant depending on $d_x$ and $d_y$.
\end{lemma}
\begin{proof}
    We use intermediate layers of $\left(d_x+d_y+1\right)n$ nodes: first $d_xn$ nodes keep the input values, next $n$ nodes compute a part of the summand in $\cF_{\textrm{wide}}$, and the last $d_yn$ nodes add and store the previous results.

    Without loss of generality, we may assume $\Omega\subset\left[0,1\right]^{d_x\times n}$.
    First, we can rewrite the weighted sum of $\cF_{\textrm{wide}}$ as
    \begin{equation}
        \cF_{\textrm{wide}}\left(X\right)[k,l] = \sum_{r=1}^{\lceil m/n\rceil}\sum_{s=1}^n v_{r,s,k,l}\cdot \rho\left(\sum_{i=1}^{d_x}\sum_{j=1}^n w_{i,j,r,s}X[i,j] + b_{r}\right).
    \end{equation}
    Then, we construct a transformer $\cT_r:\bR^{\left(d_x+d_y+1\right)\times n}\rightarrow \bR^{\left(d_x+d_y+1\right)\times n}$ to compute
    \begin{equation}
        \cT_r\left(\begin{bmatrix}
            X \\ Y_1 \\ Y_2
        \end{bmatrix}\right) = \begin{bmatrix}
            X \\ \left( \sum_{i=1}^{d_x}\sum_{j=1}^n w_{i,j,r,s}X[i,j]+b_1 \right)_{1,s} \\ Y_2 + \left( \sum_{s=1}^nv_{r,s,k,l}Y_1[1,s] \right)_{k,l}
        \end{bmatrix},
    \end{equation}
    for any $Y_1\in\bR^{1\times n}$ and $Y_2\in\bR^{d_y\times n}$. The following token-wise MLP $\cF_r$ with the activation function $\rho$ yields
    \begin{equation}
        \cF_r\circ\cT_r\left(\begin{bmatrix}
            X \\ Y_1 \\ Y_2
        \end{bmatrix}\right) \sim \begin{bmatrix}
            X \\ \rho\left(Y_1\right) \\ Y_2
        \end{bmatrix}.
    \end{equation}
    By Lemma~\ref{lemma:linear_layer}, $\cT_r$ has $C\left(d_x,d_y\right)n^2$ parameters and token-wise MLP $\cF_r$ also has $C\left(d_x,d_y\right)$ parameters. Lastly, the stack of transformer $\cT=\left(\cF_{\lceil m/n\rceil} \circ \cT_{\lceil m/n\rceil}\right) \circ \cdots \circ \left( \cF_1\circ\cT_1\right)$ induces
    \begin{align}
        &\cT\left(\begin{bmatrix}
            X \\ O_{1,n} \\ O_{d_y,n} 
        \end{bmatrix}\right)[d_x+1+k,l]
        \sim \cF_{\textrm{wide}}\left(X\right)[k,l],
    \end{align}
    and projection layer concludes the construction. The total number of parameters is $Cnm$ for a constant $C=C\left(d_x,d_y\right)$ depending on $d_x$ and $d_y$.
\end{proof}

Note that the Lemma~\ref{lemma:feedforward_network} demonstrates that transformer can reproduce MLP from $\bR^{d_x\times n}$ to $\bR^{d_y\times n}$ with the equivalent number of parameters up to constant depending on the input and output token dimensions. Therefore, we have the following theorem.

\begin{theorem}\label{thm:transformer_never_worse_than_ffn}
    Let $\Omega\subset\bR^{d_x\times n}$ be a compact domain and $f:\Omega\rightarrow\bR^{d_y\times n}$. For any $\eps>0$ and any norm $\Norm{\cdot}$ defined on functions over $\Omega$, if there exists an MLP $\cN_{\eps}$ with at most $h(\eps)$ parameters such that $\Norm{\cN_{\eps}-f}<\eps$ then there exists a transformer $\cT_{\eps}$ with at most $Ch\left(\eps\right)$ parameters such that $\Norm{\cT_{\eps}-f}<\eps$, where $C=C\left(d_x,d_y\right)$ is a constant.
\end{theorem}
The theorem shows that transformers inherit any approximation error rate achievable by MLPs up to a constant-factor overhead in the number of parameters.

\begin{remark}
    Although the construction primarily serves as an emulation argument rather than an  efficient transformer design, the attention mechanism plays an essential role in aggregating token-wise information across the sequence dimension. In particular, the transformer architecture enables global interactions between tokens while preserving approximation complexity.
\end{remark}

\begin{remark}
    Indeed, if $\FF$ can implement identity itself on a proper domain, we can replace equivalence relation `$\sim$' to equation `=' in the proof of Lemma~\ref{lemma:feedforward_network}. For instance, $\FF$ with $\relu$ activation function is the case, hence any $\relu$ network is exactly emulated by a transformer with $\relu$ activation. Furthermore, since floor activation function $\rho\left(x\right)=\lfloor x\rfloor$ is identity function on $\bZ$, the theorem covers some MLPs with floor activation, where first layer embeds continuous input to discrete Cantor set and hence values on intermediate layers are discrete.
\end{remark}

\section{Interesting Corollaries}\label{sec:corollaries}
The previous section proves that transformers are at least as expressive as MLPs. Therefore, we attain approximation error rates of transformers as corollaries from the results on MLPs.
In particular, able~\ref{tab:summary} demonstrates that a broad range of existing approximation results can be unified and recovered within our framework as direct corollaries. In this section, we further present several new approximation results for transformers obtained as corollaries.

\begin{corollary}[Corollary from \cite{yarotsky2017error}]
    Suppose $f:\bR^{d_x\times n}\rightarrow\bR^{d_y\times n}$ is in the Sobolev space in the sense that $f\left(\cdot\right)[k,l]\in W^{m,\infty}$ for all $k$ and $l$. Then there exists a transformer $\cT$ using $\relu$ activation with $O\left(\eps^{-d_xn/m}\right)$ parameters such that $\Norm{f-\cT}_{L^\infty\left(\Omega\right)}<\eps$.
\end{corollary}

This suggests that higher regularity on the target function mitigate the curse of dimensionality by dividing exponent by its regularity in terms of the number of parameters. Moreover, transformer can truly overcome the curse provided Barron-type regularity.

\begin{corollary}[Corollary from \cite{siegel2020approximation}]
    Suppose $m\in\bN$ and $f:\bR^{d_x\times n}\rightarrow\bR^{d_y\times n}$ is in the Barron space $\cB^{m+1}$ in the sense that $f\left(\cdot\right)[k,l]\in \cB^{m+1}$ for all $k$ and $l$. Then there exists a transformer $\cT$ using smooth activation function with $O\left(\eps^{-1/2}\right)$ parameters such that $\Norm{f-\cT}_{H^m\left(\Omega\right)}<\eps$.
\end{corollary}

Indeed, since our construction use deep structure to reproduce an MLP and reduce error, we can follow more recent works to cover broader Barron space \cite{liao2025spectral, song2026sobolev}. Such dimension-independent approximation results provide a theoretical justification for employing transformers in scientific machine learning, analogous to how they have underpinned MLP-based methods such as PINNs and INRs.

Furthermore, technically designed activation function could be used to obtain interesting results.
\begin{corollary}[Corollary from \cite{shen2022Fixed}]
    Let $\rho$ be the activation proposed in \cite{shen2022Fixed}: triangular-wave function on positive input and softsign function on negative input. Then, there exists a transformer $\cT$ that achieves arbitrary accuracy with fixed number of parameters.
\end{corollary}

\setlength{\heavyrulewidth}{1.2pt}  
\setlength{\lightrulewidth}{0.1pt}  
\begin{table}[h!]
    \centering
    \begin{tabular}{c cc cc c c}
        \toprule
         & Target& \multirow{2}{*}{Metric}& \multicolumn{2}{c}{Activation}& The number of& Source\\
         & space& & Attention& Feedforward& Parameters& MLP theorem\\
         
         \specialrule{1.2pt}{0.5ex}{0.5ex}
         \cite{Yun2020Are}& $C^0$& $L^p$& Softmax (with bias)& $\relu$& -& \cite{LESHNO1993861}\\
         
         \midrule
         \cite{kajitsuka2024are}& $C^0$& $L^p$& Softmax& $\relu$& -& \cite{LESHNO1993861}\\

         \midrule
         \cite{Silas2023Sumformer}& $C^0$& $L^\infty$& Softmax& $\relu$& -& \cite{yarotsky2017error}\\
         
         \midrule
         \cite{Liao2024ScalingLaws}& $\cH^\beta$& $L^\infty$& $\relu$& $\relu$& $O\left(\eps^{-d_xn/\beta}\right)$& \cite{SCHMIDTHIEBER2021119}\\

         \midrule
         \cite{jiao2025approximation}& $\cH^\beta$& $L^\infty$& Softmax& $\relu$& $O\left(\eps^{-d_xn/\beta}\right)$& \cite{SCHMIDTHIEBER2021119}\\
         
         \midrule
         \cite{Jiao2026TransformersCan}& $\cH^\beta$& $L^\infty$& Softmax& $\relu$, $floor$& $\tilde{O}\left(\eps^{-2/\beta}\right)$& \cite{Shen2021Deep}\\
         
         \midrule
         \cite{Jiao2026TransformersCan}& $\cH^\beta$& $L^\infty$& Softmax& $\relu$, $sine$, $2^x$& $O\left(\log\eps^{-1}\right)$& \cite{Jiao2023BreakCurse}\\
         
         \midrule
         \multirow{6}{*}{\textbf{New}}& $W^{m,\infty}$& $W^{m,\infty}$& \multirow{6}{*}{Softmax}& non-polynomial$^\dagger$& -& \cite{Li1996Simultaneous}\\
         & $W^{m,\infty}$& $L^\infty$& & $\relu$& $O\left(\eps^{-d_xn/m}\right)$& \cite{yarotsky2017error}\\
         & $\cH^\beta$& $L^\infty$& & $\relu$, $sine$& $O\left(\log^2\eps^{-1}\right)$& \cite{Yarotsky2020PhaseDiagram}\\
         & $\cB^{m+1}$& $H^m$& & polynomial decay$^{\dagger\ddagger}$& $O\left(\eps^{-1/2}\right)$& \cite{siegel2020approximation}\\
         & $\cB^m$& $H^m$& & $\relu$, periodic$^\dagger$& $O\left(\eps^{-1/2}\right)$& \cite{siegel2020approximation}\\
         & $\cB^{\log}$& $L^2$& & $\relu$& $O\left(\eps^{-1/2}\right)$& \cite{song2026sobolev}\\
         & $\vdots$& $\vdots$& $\vdots$& $\vdots$& $\vdots$&\\
         \bottomrule
    \end{tabular}
    \caption{Summary of approximation results for transformers and their corresponding MLP approximation theorems. Here, $\cH^\beta$ denotes the H\"older space, $\cW^{m,\infty}$ the Sobolev space, and $\cB^m$, $\cB^{\log}$ denote Barron-type spaces. The notation $^\dagger$ indicates that the activation function is required to be $n$ times continuously differentiable and non-constant, while $^\ddagger$ indicates that the activation function satisfies $\norm{\sigma^{(k)}(t)} \le C_p(1+\norm{t})^{-p}$ for some $p$ and all derivatives up to order $k\le m$.
    }
    \label{tab:summary}
\end{table}

\section{Discussion and Conclusion}\label{sec:conclusion}



\paragraph{Limitations and Discussion}
Beyond the approximation results themselves, our work suggests a conceptual shift in how transformer approximation theory may be studied. Existing analyses of transformers often rely on architecture-specific constructions tailored to individual regularity classes or approximation settings. In contrast, our result reduces transformer approximation theory to classical approximation theory for feedforward neural networks. From this viewpoint, the main challenge is no longer to repeatedly establish isolated transformer approximation theorems, but rather to understand what additional expressive or approximation advantages attention mechanisms may provide beyond classical MLP architectures.

In other words, our results naturally raise the question of whether transformers can achieve fundamentally better approximation rates than MLPs. Although our construction shows that transformers are never worse than MLPs in terms of approximation complexity, it does not guarantee that transformers are strictly better approximators than MLPs. Existing empirical evidence strongly suggests that transformers possess structural advantages in sequence modeling and high-dimensional learning tasks, yet our theory only proves that transformers can reproduce approximation properties already known for MLPs. Determining whether attention mechanisms can provably improve approximation rates, reduce effective dimensional dependence, or characterize function classes where transformers can efficiently approximate remains an important open problem.

Another important limitation is that our construction is highly non-optimal. The proof relies on sparse linear and attention operators designed primarily for emulation rather than efficient representation. The attention layers are leveraged mainly as a mechanism for controlled token aggregation and routing across sequence dimensions. Consequently, the construction likely fails to capture the true representational advantages of practical transformer architectures. It is therefore plausible that substantially more efficient constructions exist and that sharper approximation rates may be obtained by exploiting the structure of attention mechanisms more directly.

Our framework also assumes fixed sequence length and token dimensions. While this setting already covers a broad class of sequence-to-sequence approximation problems, extending the theory to more general settings would be an important direction for future work; it would be valuable to investigate transformers with causal masking, trigonometric or rotary positional encodings, adaptive sequence lengths, and autoregressive generation mechanisms. Extending the current analysis to these settings may help clarify which theoretical properties arise specifically from attention and which arise from simpler feedforward emulation.

Finally, our results suggest the possibility of developing approximation theory tailored specifically to transformer architectures. Classical Barron spaces and related function classes provide a natural theoretical framework for investigating approximation properties of MLPs. Analogously, it is plausible that there exist function spaces intrinsically aligned with attention-based architectures, where transformers achieve significantly improved approximation efficiency compared to classical feedforward networks. Identifying such spaces and characterizing their approximation rates could provide a deeper understanding for the empirical success of transformers in modern machine learning applications.

\paragraph{Conclusion}
In this paper, we established a direct connection between the approximation theory of transformers and that of multi-layer perceptrons (MLPs). By explicitly constructing transformers that emulate MLPs with only constant-factor overhead in the number of parameters for fixed token dimensions and sequence length, we showed that approximation guarantees for MLPs can be transferred directly to transformers. Consequently, approximation theorems for transformers no longer need to be derived independently for each function class or regularity assumption; instead, they follow systematically from the corresponding MLP approximation theory through an emulation principle.

This perspective provides a unified interpretation of existing transformer approximation results. In particular, previously known universal approximation theorems and approximation rates for transformers can be understood as direct corollaries of classical MLP theory. More importantly, our framework immediately extends approximation theorems on transformer to broader classes that have not previously been analyzed, including Sobolev spaces and Barron spaces. In particular, transformers inherit dimension-independent approximation rates on Barron spaces, which has been established for deep neural networks.

Overall, our results show that transformer approximation theory can be viewed through the lens of classical neural network approximation theory. By reducing transformer approximation guarantees to MLP approximation guarantees through explicit emulation, we provide a unified theoretical framework connecting these two major architectures. We hope that this perspective helps shift future research toward understanding the genuinely transformer-specific mechanisms that enable the remarkable empirical capabilities of attention-based models.

\begin{ack}
    Use unnumbered first level headings for the acknowledgments. All acknowledgments
    go at the end of the paper before the list of references. Moreover, you are required to declare
    funding (financial activities supporting the submitted work) and competing interests (related financial activities outside the submitted work).
    More information about this disclosure can be found at: \url{https://neurips.cc/Conferences/2026/PaperInformation/FundingDisclosure}.

    Do {\bf not} include this section in the anonymized submission, only in the final paper. You can use the \texttt{ack} environment provided in the style file to automatically hide this section in the anonymized submission.
\end{ack}

\section*{Note Added}
An earlier version of this manuscript, containing the main results of Section~\ref{sec:main_results}, was submitted for peer review in May 2026. These results were obtained independently of the closely related work of \cite{de2026approximation}, which subsequently came to our attention.

\newpage
\bibliographystyle{unsrt}
\bibliography{references}


\appendix
\section{Details in proof of Lemma~\ref{lemma:linear_layer}}
\begin{proof}
    Without loss of generality, we may assume $\Omega\subset \left[0,1\right]^{d_x\times n}$. 

    \paragraph{Step 1: Use positional encoding to distinguish each column.}
    Use learnable positional encoding $PE\in\bR^{d_x\times n}$ to translate each element lies in disjoint compact set: $X\mapsto X+PE$ such that
    \begin{equation}
        \left(X+PE\right)\left[:,j\right] = X[:,j] + 2j\cdot \mathbf{1}_{d_x}.
    \end{equation}
    The positional encoding uses $d_xn$ parameters.

    \paragraph{Step 2: Use a token-wise feedforward network to expand the input dimension and encode position in a one-hot vector.}
    Use token-wise feedforward network $\cF:\bR^{d_x}\rightarrow \bR^{d_x+n}$ to compute a map $\bR^{d_x\times n}\rightarrow \bR^{\left(2d_x+d_y+n\right)\times n}$:
    \begin{equation}
        \begin{pmatrix}
            X+PE
        \end{pmatrix} \mapsto
        \cF\left(X+PE\right) = \begin{pmatrix}
            X\\
            I_n\\
            O_{d_x,n}\\
            O_{d_y,n}
        \end{pmatrix}.
    \end{equation}
    Precisely, we construct the feedforward network as follows: for $z\in\bR^{d_x}$ and $i\le d_x$,
    \begin{equation}
        \cF\left(z\right) \coloneqq \sum_{j=1}^n \left(\relu\left(z-2\left(j-1\right)\cdot\mathbf{1}_{d_x}\right) - 2\relu\left(z-\left(2j-1\right)\cdot\mathbf{1}_{d_x}\right)+\relu\left(z-2j\cdot\mathbf{1}_{d_x}\right)\right).
    \end{equation}
    Note that 
    \begin{align}
        \cF\left(z\right)[i] &= \relu\left(z[i]-2\left(j-1\right)\right) - 2\relu\left(z[i]-\left(2j-1\right)\right) + \relu\left(z[i]-2j\right)\\
        &= \begin{cases}
            0 & \text{ if } z[i]<2\left(j-1\right) \text{ or } z[i]>2j,\\
            \left(z[i]-2\left(j-1\right)\right) & \text{ if } z[i]\in \left[2\left(j-1\right), 2\left(j-1\right)+1\right],\\
            \left(1-\left(z[i]-2\left(j-1\right)-1\right)\right) & \text{ if } z[i]\in \left(2\left(j-1\right)+1, 2j\right).
        \end{cases}
    \end{align}
    Then, since $X[i,j]+2\left(j-1\right) \in \left[2\left(j-1\right),2\left(j-1\right)+1\right]$ for all $i$, we have
    \begin{equation}
        \cF\left(X+PE\right)[i,:] = X[i,:], \quad i\le d_x.
    \end{equation}
    This requires a width of $3d_xn$ and depth of $2$. 
    
    For $d_x<i\le d_x+n$, define
    \begin{align}
        \cF\left(z\right)[i] &\coloneqq \sum_{j=1}^n \left[\relu\left( z[i]-2\left(j-1\right)+1 \right) - \relu\left(z[i]-2\left(j-1\right)\right)\right. \\
        &\hspace{4em} \left. - \relu\left(z[i]-2\left(j-1\right)-1\right) + \relu\left(z[i]-2j-2\right)\right].
    \end{align}
    Similarly to the case of $i\le d_x$, we have $\cF\left(X+PE\right)[i,j] = \delta_{ij}$, where $\delta_{ij}$ is the Kronecker delta. This requires a width of $4d_xn$ and a depth of $2$.
    Hence, this step requires a total width of $4d_xn$ and a depth of $2$. These are very sparse feedforward networks, but the total number of parameters of a dense 2-layer feedforward network from $\bR^{d_x}$ to $\bR^{2d_x+d_y+n}$ with $4d_xn$ hidden nodes is less than $4d_x\left(2d_x+d_y+n\right)n$.

    \paragraph{Step 3: Use one attention head to sum up across columns.}
    Choose large $C>0$ so that $\widetilde{w}_{i,j,k,l}\coloneqq w_{i,j,k,l}+C>0$ for all $i,j,k,l$. For $i\le d_x$ and $k\le d_y$, set the key and query matrices $K_{i,k},Q_{i,k}\in\bR^{n\times\left(2d_x+d_y+n\right)}$ as
    \begin{equation}
        K_{i,k}=\begin{pmatrix}
            O_{n,d_x}& I_n& O_{n,d_x}& O_{n,d_y}
        \end{pmatrix}, \quad
        Q_{i,k}=\begin{pmatrix} 
            O_{n,d_x}& \left( \log\left(\widetilde{w}_{i,j,k,l}\right) \right)_{j,l}& O_{n,d_x}& O_{n,d_y}
        \end{pmatrix}.
    \end{equation}
    Then, the attention-weight matrix becomes
    \begin{equation}
        \sigma\left[\left(K_{i,k}\begin{pmatrix}
            X \\ I_n \\ O_{d_x,n} \\ O_{d_y,n}
        \end{pmatrix}\right)^T 
        \left(Q_{i,k}\begin{pmatrix}
            X \\ I_n \\ O_{d_x,n} \\ O_{d_y,n}
        \end{pmatrix}\right)\right]
        = \sigma\left[\left( \log\left(\widetilde{w}_{i,j,k,l}\right) \right)_{j,l=1}^n \right]
        = \left( \frac{1}{\sum_{j'=1}^n \left(\widetilde{w}_{i,j',k,l}\right)}\widetilde{w}_{i,j,k,l} \right)_{j,l}.
    \end{equation}
    By multiplying this matrix on the right of the input, we attain
    \begin{align}
        &\begin{pmatrix}
            X \\ I_n \\ O_{d_x,n} \\ O_{d_y,n}
        \end{pmatrix}\sigma\left[\left(K_{i,k}\begin{pmatrix}
            X \\ I_n \\ O_{d_x,n} \\ O_{d_y,n}
        \end{pmatrix}\right)^T 
        \left(Q_{i,k}\begin{pmatrix}
            X \\ I_n \\ O_{d_x,n} \\ O_{d_y,n}
        \end{pmatrix}\right)\right] \\
        &= \begin{pmatrix}
            \left(\frac{1}{\sum_{j'=1}^n \widetilde{w}_{i,j',k,l}}\sum_{j=1}^n \widetilde{w}_{i,j,k,l}\cdot x[r,j]\right)_{r,l} \\
            \left( \frac{1}{\sum_{j'=1}^n \widetilde{w}_{i,j',k,l}}\widetilde{w}_{i,j,k,l} \right)_{j,l} \\
            O_{d_x,n} \\
            O_{d_y,n}
        \end{pmatrix}.
    \end{align}
    
    Using the Value matrix $V_{i,k}\in\bR^{\left(2d_x+d_y+n\right)\times \left(2d_x+d_y+n\right)}$ given by
    \begin{equation}
        V_{i,k} = \begin{pmatrix}
            O_{d_x,d_x}& O_{d_x,n}& O_{d_x,d_x}& O_{d_x,d_y}\\
            O_{n,d_x}& O_{n,n}& O_{d_x,d_x}& O_{d_x,d_y}\\
            I_{d_x}& O_{d_x,n}& O_{d_x,d_x}& O_{d_x,d_y}\\
            O_{d_y,d_x}& O_{d_y,n}& O_{d_y,d_x}& O_{d_y,d_y}
        \end{pmatrix},
    \end{equation}
    we attain the output
    \begin{align}
        &V_{i,k}\begin{pmatrix}
            X \\ I_n \\ O_{d_x,n} \\ O_{d_y,n}
        \end{pmatrix}
        \sigma\left[\left(K_{i,k}\begin{pmatrix}
            X \\ I_n \\ O_{d_x,n} \\ O_{d_y,n}
        \end{pmatrix}\right)^T 
        \left(Q_{i,k}\begin{pmatrix}
            X \\ I_n \\  O_{d_x,n} \\ O_{d_y,n}
        \end{pmatrix}\right)\right]\\
        &= \begin{pmatrix}
            O_{d_x,n}\\
            O_{n,n}\\
            \left(\frac{1}{\sum_{j'=1}^n \widetilde{w}_{i,j',k,l}}\sum_{j=1}^n \widetilde{w}_{i,j,k,l}\cdot x[r,j]\right)_{r,l}\\
            O_{d_y,n}
        \end{pmatrix}.
    \end{align}
    
    All of $K_{i,k}$, $Q_{i,k}$ and $V_{i,k}$ use no more than $\left(2d_x+d_y+n\right)^2$ parameters.

    \paragraph{Step 4: Use one attention head to split columns into disjoint sets.}
    Fix small $\eps>0$ such that $A=\left(1-n\eps\right)I_n+\eps$ is invertible. Define Key, Query, and Value matrices $K,Q\in\bR^{n\times\left(2d_x+d_y+n\right)}$ as
    \begin{equation}
        K=\begin{pmatrix} 
            O_{n,d_x}& I_n& O_{n,d_x}& O_{n,d_y}
        \end{pmatrix}, \quad 
        Q=\begin{pmatrix} 
            O_{n,d_x}& \left( \log\left(\left(1-n\eps\right)\mathbf{1}_{j=l}+\eps\right) \right)_{j,l}& O_{n,d_x}& O_{n,d_y}
        \end{pmatrix},
    \end{equation}
    which implies
    \begin{equation}
        \sigma\left[\left(K\begin{pmatrix}
            X \\ I_n \\ O_{d_x,n}\\ O_{d_y,n}
        \end{pmatrix}\right)^T 
        \left(Q\begin{pmatrix}
            X \\ I_n \\ O_{d_x,n}\\ O_{d_y,n}
        \end{pmatrix}\right)\right] = A.
    \end{equation}
    
    Define $B=\begin{pmatrix} 0\cdot\mathbf{1}_{d_x}& 2\cdot\mathbf{1}_{d_x}& \cdots& 2\left(n-1\right)\cdot\mathbf{1}_{d_x} \end{pmatrix}\in\bR^{d_x\times n}$ and $V\in\bR^{\left(2d_x+d_y+n\right)\times\left(2d_x+d_y+n\right)}$ as
    \begin{equation}
        V= \begin{pmatrix}
            O_{d_x,d_x}& O_{d_x,n}& O_{d_x,d_x}&  O_{d_x,d_y}\\
            O_{n,d_x}& O_{n,n}& O_{n,d_x}& O_{d_x,d_y}\\
            O_{d_x,d_x}& BA^{-1} & O_{d_x,d_x}& O_{d_x,d_y}\\
            O_{d_y,d_x}& O_{d_y,n}& O_{d_y,d_x}& O_{d_y,d_y}.
        \end{pmatrix}.
    \end{equation}
    Then we have
    \begin{equation}
        V\begin{pmatrix}
            X \\ I_n \\ O_{d_x,n} \\ O_{d_y,n}
        \end{pmatrix}
        \sigma\left[\left(K\begin{pmatrix}
            X \\ I_n \\ O_{d_x,n} \\ O_{d_y,n}
        \end{pmatrix}\right)^T 
        \left(Q\begin{pmatrix}
            X \\ I_n \\ O_{d_x,n} \\ O_{d_y,n}
        \end{pmatrix}\right)\right]
        = V\begin{pmatrix}
            XA \\ A \\ O_{d_x,n} \\ O_{d_y,n}
        \end{pmatrix}
        = \begin{pmatrix}
            O_{d_x,n} \\ O_{n,n} \\ B \\ O_{d_y,n} 
        \end{pmatrix}.
    \end{equation}

    Hence, after the self-attention with two heads, 
    \begin{align}
        \attn_{i,k}\left(Z\right) = Z + V_{i,k}Z\cdot\sigma\left[\left(K_{i,k}Z\right)^TQ_{i,k}Z\right] + VZ\cdot\sigma\left[\left(KZ\right)^TQZ\right]
    \end{align}
    maps
    \begin{equation}
        \begin{pmatrix} 
            X \\ I_n \\ O_{d_x,n} \\ Y 
        \end{pmatrix} 
        \mapsto \begin{pmatrix}
            X \\ I_n \\ \left(\frac{1}{\sum_{j'=1}^n \widetilde{w}_{i,j',k,l}}\sum_{j=1}^n \widetilde{w}_{i,j,k,l}\cdot x[r,j] + 2\left(l-1\right)\cdot\mathbf{1}_{d_x}\right)_{r,l} \\ Y
        \end{pmatrix}.
    \end{equation}
    These two attentions use $3\left(2d_x+d_y+n\right)^2 + \left(2d_x+d_y+2n\right)\left(2d_x+d_y+n\right)$ parameters.
    
    \paragraph{Step 5: Use a token-wise feedforward network to multiply a distinct constant to each column.}
    Note that in the third block of the above output, we have
    \begin{equation}
        \frac{1}{\sum_{j'=1}^n \widetilde{w}_{i,j',k,l}}\sum_{j=1}^n \left(\widetilde{w}_{i,j,k,l}\cdot x[r,j] + 2\left(j-1\right)\right) \in \left[2\left(l-1\right), 2\left(l-1\right)+1\right].
    \end{equation}
    Similarly to step 2, we construct the feedforward network $\cF_{i,k}:\bR^{2d_x+d_y+n}\rightarrow\bR^{2d_x+dy+n}$ as follows: for any $z\in\bR^{d_x}$ and $r\le d_x$, define $\cF$ as
    \begin{align}
        &\cF_{i,k}\left(z\right)[d_x+n+r] \\
        &= \sum_{l=1}^n \left(\sum_{j'=1}^n \widetilde{w}_{i,j',k,l}\right) \cdot \left(\relu\left(z_{d_x+n+r}-2\left(l-1\right)\right)-2\relu\left(z_{d_x+n+r}-2\left(l-1\right)-1\right) \right.\\
        &\hspace{12em}\left.+\relu\left(z_{d_x+n+r}-2\left(l-1\right)-2\right)\right).
    \end{align}
    This implies
    \begin{equation}
        \cF_{i,k}\left(\frac{1}{\sum_{j'=1}^n \widetilde{w}_{i,j',k,l}}\sum_{j=1}^n \widetilde{w}_{i,j,k,l}\cdot x[r,j] + 2\left(l-1\right)\right)[d_x+n+r,l] = \sum_{j=1}^n \widetilde{w}_{i,j,k,l}\cdot x[r,j].
    \end{equation}
    Defining the other weights for $\cF_{i,k}$ to satisfy
    \begin{equation}
        \cF_{i,k}\left(\begin{pmatrix}
            X \\ I_n \\ \left(\frac{1}{\sum_{j'=1}^n \widetilde{w}_{i,j',k,l}}\sum_{j=1}^n \widetilde{w}_{i,j,k,l}\cdot x[r,j] + 2\left(l-1\right)\right)_{r,l} \\ Y
        \end{pmatrix}\right) = \begin{pmatrix}
            X \\ I_n \\ \left(\sum_{j=1}^n \widetilde{w}_{i,j,k,l}\cdot x[r,j]\right)_{r,l} \\ Y
        \end{pmatrix}.
    \end{equation}
    Let $E_{i,k}=\left( \delta_{sk}\cdot \delta_{ri} \right)_{s,r}\in\bR^{d_y\times d_x}$ be a matrix with a single non-zero element at $\left(k,i\right)$ component. The token-wise linear map that multiplies $E_{i,k}$ and obtain the output of the $\left(i,j\right)$-th transformer block:
    \begin{align}
        &\begin{pmatrix}
            I_{d_x}& O_{d_x,n}& O_{d_x,d_x}& O_{d_x,d_y}\\
            O_{n,d_x}& I_n& O_{n,d_x}& O_{n,d_y}\\
            O_{d_x,d_x}& O_{d_x,n}& O_{d_x,d_x}& O_{d_x,d_y}\\
            O_{d_y,d_x}& O_{d_y,n}& E_{i,k}& I_{d_y}
        \end{pmatrix}
        \begin{pmatrix}
            X \\ I_n \\ \left(\sum_{j=1}^n\tilde{w}_{i,j,k,l}\cdot x[r,j]\right)_{r,l} \\ Y
        \end{pmatrix}\\
        &=\begin{pmatrix}
            X \\ I_n \\ O_{d_x,n} \\ Y + \left( \mathbf{1}_{s=k}\cdot \sum_{j=1}^n\tilde{w}_{i,j,k,l}\cdot X[i,j]\right)_{s,l}
        \end{pmatrix}.
    \end{align}
    The first feedforward network uses fewer than $4\left(2d_x+d_y+n\right)^2$ parameters, and the following linear map uses $\left(2d_x+d_y+n\right)^2$ parameters. Therefore, this step uses at most $5\left(2d_x+d_y+n\right)^2$ parameters.

    As a result, we have a transformer block $\cT_{i,k}$ consisting of a two-head attention layer and a token-wise feedforward network that computes
    \begin{equation}
        \cT_{i,k}\left(\begin{pmatrix}
            X \\ I_n \\ O_{d_x,n} \\ Y
        \end{pmatrix}\right)
        =\begin{pmatrix}
            X \\ I_n \\ O_{d_x,n} \\ Y + \left( \mathbf{1}_{s=k}\cdot \sum_{j=1}^n\tilde{w}_{i,j,k,l}\cdot X[i,j]\right)_{s,l}
        \end{pmatrix},
    \end{equation}
    and have less than $10\left(2d_x+d_y+n\right)^2$ parameters.

    \paragraph{Step 6: Repeat for all $i$ and $k$.}
    By stacking the transformer blocks for each $i$ and $k$, and composing this transformer after the token-wise feedforward network encoder, we have the transformer
    \begin{equation}
        \cT_{d_x,d_y}\circ\cdots\circ\cT_{d_x,1}\circ\cT_{d_x-1,d_y}\circ\cdots\cT_{1,1}\circ \cF\left(X+PE\right),
    \end{equation}
    with less than $10d_xd_y\left(2d_x+d_y+n\right)^2$ parameters such that
    \begin{align}
        \left(\cT_{d_x,d_y}\circ\cdots\circ\cF\left(X+PE\right)\right)[2d_x+n+k,l] &= \sum_{i=1}^{d_x}\sum_{j=1}^n \tilde{w}_{i,j,k,l}\cdot X[i,j].
    \end{align}

    \paragraph{Step 7: Use one attention and linear layer to translate $\widetilde{w}_{i,j,k,l}$ to $w_{i,j,k,l}$.}
    Set $K_{\textrm{avg}}=Q_{\textrm{avg}}=O_{n,n}\in\bR^{n\times n}$ and $V_{\textrm{avg}}\in\bR^{\left(2d_x+d_y+n\right)\times \left(2d_x+d_y+n\right)}$ as
    \begin{equation}
                V_{\textrm{avg}} = \begin{pmatrix}
            O_{d_x,d_x}& O_{d_x,n}& O_{d_x,d_x}&  O_{d_x,d_y}\\
            O_{n,d_x}& O_{n,n}& O_{n,d_x}& O_{d_x,d_y}\\
            O_{d_x,d_x}& O_{d_x,n} & O_{d_x,d_x}& O_{d_x,d_y}\\
            -nC\cdot\mathbf{1}_{d_y,d_x}& O_{d_y,n}& O_{d_y,d_x}& O_{d_y,d_y}
        \end{pmatrix}
        .
    \end{equation}
    This outputs
    \begin{align}
        &V_{\textrm{avg}}\begin{pmatrix}
            X \\ I_n \\ O_{d_x,n} \\ Y
        \end{pmatrix}
        \sigma\left[\left(K_{\textrm{avg}}\begin{pmatrix}
            X \\ I_n \\ O_{d_x,n} \\ Y
        \end{pmatrix}\right)^T 
        \left(Q_{\textrm{avg}}\begin{pmatrix}
            X \\ I_n \\ O_{d_x,n} \\ Y
        \end{pmatrix}\right)\right]\\
        &= \begin{pmatrix}
            O_{d_x,n} \\ O_{n,n} \\ O_{d_x,n} \\ -C\cdot \left(\sum_{i=1}^{d_x}\sum_{j=1}^n X[i,j]\right)\cdot\mathbf{1}_{d_y,n}
        \end{pmatrix}.
    \end{align}
    Hence, the final attention layer is
    \begin{equation}
        \attn_{\textrm{avg}}\left(Z\right) = Z + V_{\textrm{avg}}Z\cdot\sigma\left[\left(K_{\textrm{avg}}Z\right)^TQ_{\textrm{avg}}Z\right]
    \end{equation}
    and following linear layer to project each token onto the last $d_y$ dimension
    \begin{equation}
        \cL\left(Z\right) = \begin{pmatrix}
            O_{d_y,d_x}& O_{d_y,n}& O_{d_y,d_x}& I_{d_y}
        \end{pmatrix}Z
    \end{equation}
    conclude the proof. The constructed transformer is
    \begin{equation}
        \cT \coloneqq \cL\circ\attn_{\textrm{avg}}\circ\cT_{d_x,d_y}\circ\cdots\circ\cT_{1,1}\circ\cF\left(X+PE\right)
    \end{equation}
    and have less than $C\left(d_x,d_y\right)n^2$ parameters.
\end{proof}

\section{Broader Impact}
Our work is primarily theoretical and aims to improve the mathematical understanding of transformer architectures by establishing a unified approximation framework connecting transformers and classical multi-layer perceptrons (MLPs). A deeper theoretical understanding of transformer approximation capabilities may contribute to the development of more reliable and efficient machine learning models in scientific computing, natural language processing, and data-driven modeling. At the same time, advances in transformer theory may indirectly accelerate the development of large-scale technologies such as LLM, whose societal impacts include both beneficial applications and potential risks such as misuse, automation bias, or unequal access to computational resources. In this regard, theoretical investigation is important for ensuring that progress in machine learning benefits society broadly.



\end{document}